\documentclass{article}

\usepackage[main, final]{neurips_2026}
\makeatletter
\renewcommand{\@noticestring}{}
\makeatother

\usepackage[utf8]{inputenc} 
\usepackage[T1]{fontenc}    
\usepackage{hyperref}       
\usepackage{url}            
\usepackage{booktabs}       
\usepackage{amsfonts}       
\usepackage{nicefrac}       
\usepackage{microtype}      
\usepackage{xcolor}         

\usepackage{algorithm}
\usepackage{amsmath,amssymb,mathtools}
\usepackage{array,tabularx}
\usepackage{graphicx}
\usepackage{tikz}
\usetikzlibrary{positioning, arrows.meta, calc, decorations.pathreplacing, shapes.geometric, backgrounds}
\usepackage{enumitem}
\usepackage{algpseudocode}

\newcommand{\EOS}{\texorpdfstring{\textnormal{\textless EOS\textgreater}}{<EOS>}}

\newcommand{\SFT}{\textsc{sft}}
\newcommand{\KL}{\operatorname{KL}}

\newcommand{\clip}{\operatorname{clip}}

\newcommand{\Root}{\mathcal{R}}
\newcommand{\Child}{\mathcal{C}}
\newcommand{\Group}{\mathcal{G}}

\newcommand{\eps}{\varepsilon}

\newcommand{\ModelName}{Confucius4-T3PO}
\newcommand{\SIBS}{SIBS}
\newcommand{\SIBSfull}{Sentence-wise Iterative Beam Search Segmentation}
\newcommand{\FATGRPO}{FAT-GRPO}
\newcommand{\FATGRPOfull}{Frontier-Aware Trajectory-GRPO}
\newcommand{\SPA}{SPA}
\newcommand{\SPAfull}{Satisficing Pareto Advantage}

\title{Confucius4-T3PO: simulTaneous Translation via pareTo Policy Optimization}

\author{%
  Lixin Wu \quad  Yunfei Liu \quad  Qiao Cheng \quad Yitao Duan \\
  NetEase Youdao, Beijing, China\\  
  \texttt{\{wulixin, liuyf16, chengqiao, duan\}@rd.netease.com} \\
}

\begin{document}

\maketitle

\begin{abstract}

Simultaneous machine translation (SiMT) must balance translation quality against latency through irrevocable READ/WRITE decisions at every step. Adapting a large language model to this setting requires both suitable streaming supervision and effective optimization of conflicting objectives. We present \ModelName{}, a text-to-text SiMT model trained through a two-stage pipeline. First, Sentence-wise Iterative Beam Search Segmentation (\SIBS{}) constructs segment-aligned data using the target model itself as the translator. It combines latency-guided segmentation sampling with soft linguistic weights and iterative beam search scored by full-text translation quality, providing model-aligned supervision for streaming cold-start. Second, Frontier-Aware Trajectory-GRPO (\FATGRPO{}) augments sampled rollouts with shared-prefix alternatives that explore earlier or later commitment. Its Satisficing Pareto Advantage (\SPA{}) prioritizes quality-aware Pareto ranks and regulates within-rank latency preferences, rather than ordering all trajectories by a fixed-weight scalar reward. This encourages exploration of quality--latency trade-offs while discouraging low-quality, low-latency shortcuts. Built on Qwen2.5-14B-Instruct, our model achieves 86.95 COMET with a mean source-segment length of 4.50 words on ACL 60/60 English--Chinese; its low-latency setting achieves 85.65 COMET at 2.82 words. Evaluations on RealSI, newstest2021, and CoVoST~2 further characterize its quality--latency trade-offs, and training comparisons show greater frontier advancement than a scalar-reward GRPO baseline. We release the model at \url{https://github.com/netease-youdao/Confucius4-T3PO}.

\end{abstract}

\section{Introduction}
\label{sec:intro}

Simultaneous machine translation (SiMT) produces translations before the complete source is available. Unlike offline translation, it must decide repeatedly whether to wait for additional source context (READ) or commit a translation segment (WRITE)~\cite{dalvi2018incremental,ma2019stacl}. Waiting provides more context but delays output; committing earlier reduces waiting but risks errors that cannot be revised. For a decoder-only language model, each committed segment also becomes part of the history conditioning subsequent decisions and translations. SiMT therefore requires more than accurate translation of partial inputs: it requires an online policy that improves the attainable quality--latency trade-off.

Adapting a general-purpose translation model to SiMT presents two complementary challenges. The first is obtaining supervision for streaming decisions. Human interpretation corpora provide segment-aligned examples, but require costly collection and annotation~\cite{javorsky2025mockconf,machacek2021esic}. Automatic construction from parallel corpora or large language models offers a scalable alternative~\cite{han2021monotonic,makinae2024simulmustc,sakai2024llmsi}. However, reordering rules and prompted segmentation can impose boundary preferences that do not jointly account for the desired segment length, the target model's translation capability, and the downstream effects of an early commitment. This motivates a construction procedure that evaluates candidate segmentations using the model that will learn from them and the quality of the complete resulting translation.

The second challenge is optimizing the streaming policy beyond its supervised initialization. A finite group of independently sampled rollouts may contain different translations but similar commitment schedules, limiting exploration of alternative quality--latency trade-offs. Moreover, scalar-reward approaches combine quality and latency using a prescribed exchange rate~\cite{xu2025seqpo,ouyang2026hpo}. Even when optimized exactly, a fixed-weight linear objective need not select all Pareto-optimal trade-offs; unsupported points on a non-convex frontier cannot be recovered by varying linear weights alone~\cite{bhatnagar2026pareto,hayes2022practical,liu2024omd}. Pareto-aware comparison offers an alternative, but dominance alone can still favor poor translations that remain non-dominated solely because of very low latency. Effective policy learning must therefore broaden the candidate schedules while preserving a preference for adequate translation quality.

We address these challenges with a two-stage pipeline. For streaming cold-start, we introduce \SIBSfull{} (\SIBS{}), which uses the target model itself to translate candidate segmentations. Latency-guided sampling and soft linguistic weights propose boundaries, while sentence-wise iterative beam search evaluates their downstream effects through full-text translation quality. The resulting segment-aligned data teaches a decoder-only model to interleave source and target segments and make READ/WRITE decisions.

For subsequent reinforcement learning, we introduce \FATGRPOfull{} (\FATGRPO{}). It augments sampled root trajectories with shared-prefix children that split or merge a commitment boundary and regenerate the affected continuation. We then compute trajectory-level advantages using \SPAfull{} (\SPA{}): a within-group median quality floor modifies Pareto ranking, while latency clipping and group-mean gating regulate preferences within each rank. Thus, Pareto rank takes priority over the within-rank scalar score, without assuming a convex frontier or guaranteeing recovery of the entire frontier.

We evaluate the resulting \ModelName{} model on English--Chinese and Chinese--English benchmarks. On ACL 60/60 English--Chinese, it achieves 86.95 COMET at a mean source-segment length of 4.50 words, compared with 85.48 COMET at 10.29 words for EAST-8B's lowest-latency setting. A shared inference-time decision threshold exposes additional operating points using the same weights, with the associated quality changes reported explicitly. Comparisons with speech-based systems use source-axis latency projections rather than wall-clock end-to-end latency; the model itself is text-to-text. Training-time comparisons further show greater frontier advancement for \FATGRPO{} than for the scalar-reward GRPO baseline.

Our main contributions are summarized as follows:
\begin{enumerate}[leftmargin=2em]
  \item \textbf{Model-aligned streaming supervision.} \SIBS{} combines target-model translation, latency-guided boundary sampling, and iterative search with full-text quality feedback to construct segment-aligned cold-start data without annotated human interpretation.
  \item \textbf{Pareto-aware trajectory optimization.} \FATGRPO{} combines local split/merge rollout augmentation with \SPA{}, prioritizing quality-satisficing Pareto ranks and regulating within-rank latency preferences for joint quality--latency learning.
  \item \textbf{A streaming model and empirical evaluation.} We release \ModelName{}, a text-to-text SiMT model for bidirectional Chinese--English translation, and evaluate its quality--latency performance, inference-time operating points, and training-time frontier evolution.
\end{enumerate}
\section{Related Work}
\label{sec:related}

\subsection{Segment-Aligned Data Construction}
\label{sec:related-corpus}

Segment-aligned data provides supervision for READ/WRITE decisions and initializes policies for subsequent on-policy learning. Human interpretation corpora pair source speech segments with the interpreter's corresponding translations~\cite{cheng2025seedliveinterpret,javorsky2025mockconf,machacek2021esic,zhao2024naist}. These corpora capture human commitment decisions, but collection and annotation are costly, and their scale and language coverage are limited. An alternative is to construct segment-aligned data from offline parallel corpora. Existing methods reorder target text into chunks aligned monotonically with the source~\cite{han2021monotonic}, extract monotonic training sets~\cite{liu2023simustc}, or infer alignment boundaries from changes in conditional log-likelihood across source prefixes~\cite{labiausse2025hibiki}. These approaches avoid collecting interpretation data, but substantial word-order differences between languages can lead to long segments and high latency.

LLM-based pipelines use prompted interpretation strategies, such as monotonic chunking and salami tactics, to generate segmented translations at different latency levels~\cite{fu2025east,fu2025easist,makinae2024simulmustc,sakai2024llmsi}. They use a single LLM for segmentation and translation, producing competitive-quality data at controllable cost without manual annotation. However, differences between teacher and student capabilities can make the generated trajectories difficult for the student to learn. One-shot segmentation also limits consideration of downstream translation effects, while restrictive segmentation rules narrow the candidate boundary space. These limitations motivate a construction method that uses the target model to evaluate candidate segmentations and their downstream effects.

\subsection{Policy Learning and Multi-Objective Optimization}

Reinforcement learning formulates SiMT as a sequential decision problem in which a policy chooses whether to READ more source input or WRITE a translation, balancing quality and latency. Grissom II et al.~\cite{grissom2014rl} introduced an RL formulation for learning this policy. Recent work extends policy learning to LLM-based SiMT. SeqPO-SiMT~\cite{xu2025seqpo} combines COMET-based quality and AL-based latency in a fixed-weight scalar reward. SimulPL~\cite{yu2025simulpl} incorporates latency preferences through an output-length constraint in a DPO-style objective. Hibiki-Zero~\cite{labiausse2026hibikizero} uses GRPO with group-normalized rewards combining process and global BLEU. HPO~\cite{ouyang2026hpo} assigns the worst latency score to outputs below a quality threshold, then combines separately normalized quality and latency scores in a weighted sum. These methods express quality--latency preferences through scalar rewards or constraints rather than explicit Pareto comparisons.

Multi-objective policy optimization offers alternatives to fixed-weight scalarization, whose limitations motivate methods for exploring non-convex Pareto frontiers~\cite{bhatnagar2026pareto,liu2024omd,lu2025learning}. GD$^2$PO~\cite{liu2026gd2po} detects conflicting reward advantages across rollouts and filters samples using hard masks or signal-to-noise criteria. ParetoPO~\cite{li2026paretopo} combines hypervolume-driven dynamic scalarization with non-dominated sorting to derive advantages from Pareto ranks. GAPO~\cite{li2025gapo} computes separate gradients for each objective and adaptively scales them to obtain balanced updates. To our knowledge, Pareto dominance has not previously been used to define advantages for SiMT. SPA addresses this gap.

\section{Preliminaries}
\label{sec:problem}

\providecommand{\Read}{\textsc{read}}
\providecommand{\Write}{\textsc{write}}

\subsection{Problem Formulation}
\label{sec:state}

\paragraph{Source and target sequences.}
Let $X=(x_1,\ldots,x_{|X|})$ be a source text and $Y=(y_1,\ldots,y_{|Y|})$ its translation, with words or characters as source and target units. The source arrives in $T$ chunks with boundaries $0=n_0<n_1<\cdots<n_T=|X|$. At step $t$, only the prefix $X_{\le n_t}=(x_1,\ldots,x_{n_t})$ is available. We write $X_{(a,b]}=(x_{a+1},\ldots,x_b)$ for a source span. Each data instance is a parallel pair
\begin{equation}
  d = (X, Y^\star),
  \label{eq:data}
\end{equation}
where $Y^\star$ is a reference translation of $X$ used to evaluate translation quality.

\paragraph{READ/WRITE actions and segments.}
Using READ/WRITE actions~\cite{gu2017learning,ma2019stacl}, our system takes one action after each chunk arrives: READ waits for the next chunk, while WRITE emits a non-empty target segment. Formally,
\begin{equation}
  a_t \in \{\Read\} \cup \{\Write(v) : v \neq \varnothing\},
  \label{eq:action}
\end{equation}
For a trajectory with $J$ WRITE actions, let $g(j)$ be the number of source units read at the $j$-th WRITE, with $g(0)=0$. Each $g(j)$ is a chunk boundary and is the segment-level counterpart of the read position in prefix-to-prefix translation~\cite{ma2019stacl}. The $j$-th WRITE commits a source--target segment pair
\begin{equation*}
  u_j = X_{(g(j-1),\, g(j)]}, \qquad
  v_j = (y_{m_{j-1}+1}, \ldots, y_{m_j}), \qquad
  m_0 = 0, \qquad m_j = |v_1| + \cdots + |v_j|,
\end{equation*}
that is, $u_j$ is the source span received since the previous WRITE and $v_j$ is the target segment emitted at that WRITE, so that the output is $Y = v_1 \oplus \cdots \oplus v_J$, where $\oplus$ denotes sequence concatenation throughout.

\paragraph{State.}
Let $j_t$ be the number of WRITE actions taken before step $t$. The decision state at step $t$ is
\begin{equation}
  s_t = (h_t, c_t), \qquad
  h_t = \big((u_1, v_1), \ldots, (u_{j_t}, v_{j_t})\big), \qquad
  c_t = X_{(g(j_t),\, n_t]},
  \label{eq:state}
\end{equation}
where the history $h_t$ contains all committed segment pairs and the buffer $c_t$ contains the uncommitted source units received since the previous WRITE. By construction, $u_1 \oplus \cdots \oplus u_{j_t} \oplus c_t = X_{\le n_t}$ and $v_1 \oplus \cdots \oplus v_{j_t}$ is the target prefix output so far; $s_t$ is therefore the pair of source prefix and target prefix in prefix-to-prefix translation~\cite{ma2019stacl}, together with their segment-level commitment pairing. For $1 \le t < T$, the state evolves as
\begin{equation}
  (h_{t+1}, c_{t+1}) =
  \begin{cases}
    \big(h_t,\; c_t \oplus X_{(n_t,\, n_{t+1}]}\big), & a_t = \Read, \\
    \big(h_t \oplus (c_t, v),\; X_{(n_t,\, n_{t+1}]}\big), & a_t = \Write(v),
  \end{cases}
  \label{eq:transition}
\end{equation}
After READ, the next chunk extends the current buffer. After WRITE, $(c_t,v)$ is appended to the committed history, and the next chunk starts a new buffer.

\paragraph{Policy and objective.}
A policy $\pi_\theta(a_t \mid s_t)$ defines an action distribution at each state. Given the source stream $X$ of an instance $d = (X, Y^\star)$, starting from $s_1 = (\varnothing, X_{(0, n_1]})$ and evolving deterministically via Eq.~\eqref{eq:transition}, one episode takes one action per chunk to generate a trajectory $\tau = \big((s_1, a_1), \ldots, (s_T, a_T)\big)$ under the induced trajectory distribution
\begin{equation*}
  p_\theta(\tau \mid X) = \prod_{t=1}^{T} \pi_\theta(a_t \mid s_t),
\end{equation*}
whose output is $Y^\tau = v_1 \oplus \cdots \oplus v_J$ with delays $g(1), \ldots, g(J)$.

Let $q(\tau)$ denote the quality of $Y^\tau$ with respect to $Y^\star$ and $\ell(\tau)$ a latency metric computed from the delays, both being quantifiable proxy metrics that can be instantiated by the evaluation protocol (Section~\ref{sec:exp-setup}) or by the training reward (Section~\ref{sec:grpo}). Additional source context can improve translation quality $q(\tau)$, typically at the cost of greater latency $\ell(\tau)$, leading to the bi-objective problem
\begin{equation*}
  \max_\theta \;\; \Big( \mathbb{E}_{\tau \sim p_\theta(\cdot \mid X)}\big[q(\tau)\big],\; -\mathbb{E}_{\tau \sim p_\theta(\cdot \mid X)}\big[\ell(\tau)\big] \Big),
\end{equation*}
whose Pareto-optimal solutions define a quality--latency frontier. Section~\ref{sec:grpo} addresses this trade-off through trajectory-level optimization.

\subsection{Interleaved Decoding with a Decoder-Only LLM}
\label{sec:interleave}
\begin{figure}[t]
\centering
\includegraphics[width=0.98\linewidth]{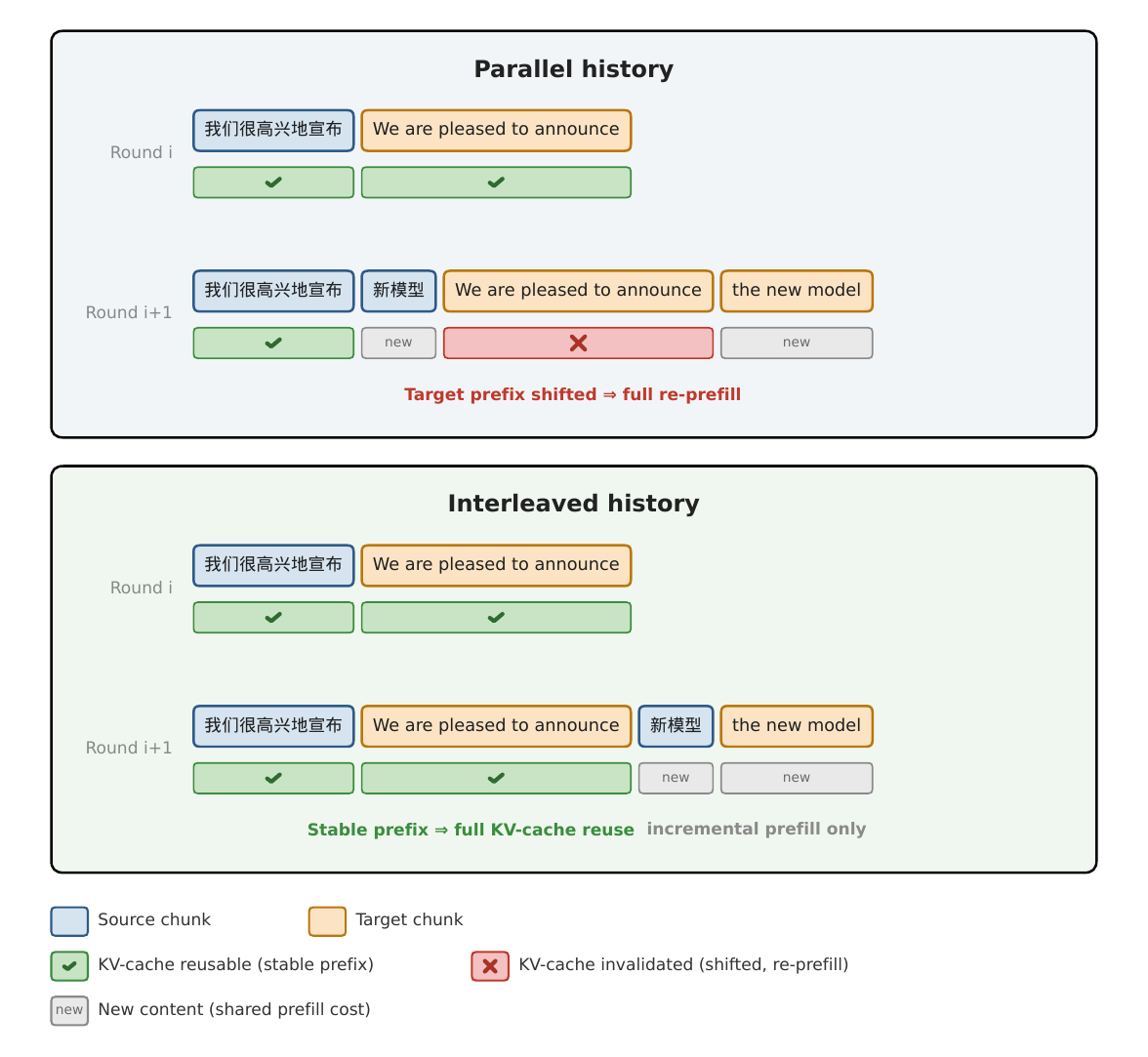}
\caption{Prefix/KV-cache reuse of the interleaved history compared with the parallel history. Top: in the parallel history, the new source segment of round $i{+}1$ must be inserted before the $\langle$TGT$\rangle$ marker, so the committed target prefix is shifted and its KV cache is invalidated, requiring a full re-prefill. Bottom: in the interleaved history, the new segment pair is appended to the tail, so the committed prefix is stable at the token level, its KV cache is fully reused, and only the new content needs to be prefilled.}
\label{fig:cache-interleave}
\end{figure}

\paragraph{Interleaved history.}
Since we use a standard decoder-only LLM as the policy $\pi_\theta$, which receives the state $s_t$ as a prompt, the serialization of $s_t$ determines whether computation can be reused across decision steps. Following EAST~\cite{fu2025east} and InfiniSST~\cite{ouyang2025infiniSST}, which interleave source and target content in temporal order, we serialize the state as
\begin{equation*}
  \mathrm{Prompt}(s_t) = I \oplus
  (u_1, v_1) \oplus \cdots \oplus (u_{j_t}, v_{j_t}) \oplus c_t,
\end{equation*}
where $I$ is the fixed instruction that specifies the translation direction, and each committed pair $(u_j, v_j)$ is written as the source segment followed by its target segment, with delimiter tokens marking segment boundaries. A committed pair only ever appears as an appended block, so the committed history is a token-level stable prefix across adjacent decision steps and its KV cache can be fully reused (Figure~\ref{fig:cache-interleave}, bottom). 

\paragraph{Actions as generated text.}
Given $\mathrm{Prompt}(s_t)$, the model generates a response $o_t \sim \pi_\theta(\cdot \mid \mathrm{Prompt}(s_t))$, and the action of Eq.~\eqref{eq:action} is read off from $v_t = \operatorname{vis}(o_t)$, i.e., $o_t$ with the end token removed:
\begin{equation*}
  a_t =
  \begin{cases}
    \Read, & v_t = \varnothing \quad (o_t = \EOS{}), \\
    \Write(v_t), & v_t \neq \varnothing.
  \end{cases}
\end{equation*}
The policy $\pi_\theta(a_t \mid s_t)$ of Section~\ref{sec:state} is thus the probability of $o_t$ under the LLM, and we store $o_t$ together with $(s_t, a_t)$ in the trajectory so that each step can be used as a training sample. The same LLM therefore acts as both the translator and the policy. Algorithm~\ref{alg:decode} summarizes online decoding with the interleaved history. 

\begin{algorithm}[t]
\caption{Online Streaming Decoding with the Interleaved History}
\label{alg:decode}
\small
\begin{algorithmic}[1]
\Require source chunks $X_{(n_0,n_1]}, \ldots, X_{(n_{T-1},n_T]}$, policy $\pi_\theta$
\Ensure trajectory $\tau$, final translation $Y^\tau$
\State $h \gets [\,]$, $c \gets \varnothing$, $\tau \gets [\,]$
\For{$t = 1, \ldots, T$}
  \State $c \gets c \oplus X_{(n_{t-1},\, n_t]}$; \quad $s \gets (h, c)$
  \State $o \sim \pi_\theta(\cdot \mid \mathrm{Prompt}(s))$; \quad $v \gets \operatorname{vis}(o)$
  \If{$v = \varnothing$}
    \State $a \gets \Read$
  \Else
    \State $a \gets \Write(v)$; \quad $h \gets h \oplus (c, v)$; \quad $c \gets \varnothing$
  \EndIf
  \State $\tau \gets \tau \oplus [(s, o, a)]$
\EndFor
\If{$c \neq \varnothing$}
  \State $v \gets$ translation of $c$ given $h$; \quad $h \gets h \oplus (c, v)$ \Comment{forced final WRITE}
\EndIf
\State $Y^\tau \gets v_1 \oplus \cdots \oplus v_J$ for $h = ((u_1, v_1), \ldots, (u_J, v_J))$
\State \Return $\tau$, $Y^\tau$
\end{algorithmic}
\end{algorithm}

\section{Data Construction and Streaming Cold-Start}
\label{sec:sft}
A general-purpose instruction-tuned model cannot acquire interleaved streaming translation through prompt engineering alone. We therefore adapt it using segment-aligned data. This section describes automatic data construction (Section~\ref{sec:sibs}) and its conversion into supervision for streaming cold-start (Section~\ref{sec:sft-training}).

\subsection{Segment-Aligned Translation Data Construction}
\label{sec:sibs}

\subsubsection{\SIBSfull{}}

As discussed in Section~\ref{sec:related-corpus}, segment-aligned data construction follows three main approaches: annotated human interpretation, parallel-corpus conversion, and LLM-driven construction. LLM-driven construction benefits from increasingly capable models and lower costs than human interpretation data. However, it has three related limitations. First, a teacher--student capability mismatch can make translations generated by a stronger teacher difficult for the student to learn. Second, one-shot segmentation does not evaluate how an early boundary affects subsequent translations. Third, handcrafted rules or LLM boundary preferences can act as hard constraints, restricting the segmentation space and the diversity of the resulting data.

To address the aforementioned limitations, we propose \SIBS{} (\SIBSfull{}): it uses the target model itself as the translator and the global feedback of full-text translation quality as the search signal, and searches the segmentation space through latency-based segmentation-point sampling reweighted by soft linguistic weights and sentence-wise beam search. Since the target model is an instruction-following model, it can be adapted to translate incomplete segments through a simple prompt modification, avoiding the need for an additional incremental translator. A detailed account of how \SIBS{} addresses each of these limitations is provided in Section~\ref{sec:sibs-design-motivation}. We do not adopt longest stable prefix matching, as used for streaming ASR in R2T2~\cite{huang2026r2t2}, to determine segmentation points, because this approach does not provide explicit control over latency. For language pairs with substantial word-order differences, the resulting aligned data have markedly longer segments on average and include a fraction of excessively long segments.

\smallskip
\textbf{Problem formulation.}
Given a source-language text $X$, which is a paragraph consisting of multiple sentences, and a reference translation $Y^\star$ generated offline by the target model $\pi_0$, the goal is to construct a segmentation scheme $\mathcal{P} = (u_1, \ldots, u_J)$ guided by a target segment-length hyperparameter $L^{*}$, together with a translation sequence $(v_1, \ldots, v_J)$ satisfying:
\begin{equation*}
  \bigoplus_{j=1}^{J} u_j = X, \quad \bigoplus_{j=1}^{J} v_j \approx Y^\star.
\end{equation*}
The optimization objective is:
\begin{equation*}
  \mathcal{P}^* = \arg\max_{\mathcal{P} \in \mathcal{C}(X;L^{*})} \; \Phi\big(\pi_0(\mathcal{P}), Y^\star\big),
\end{equation*}
where $\mathcal{C}(X;L^{*})$ denotes the set of complete segmentation candidates explored by the sampling-and-beam-search procedure for $X$. Here, $L^{*}$ guides the sampling toward a target average segment length rather than enforcing an exact value at either the paragraph or corpus level. Offline decoding yields $Y^\star := \pi_0(X)$, whereas streaming decoding yields $v_j := \pi_0(h_j,u_j)$ and $\pi_0(\mathcal{P}) := \bigoplus_{j=1}^{J} v_j$, where $h_j=(u_i,v_i)_{i<j}$ contains all previously committed source--translation pairs. For brevity, the same symbol $\pi_0$ denotes the target model and its decoded outputs under these two strategies. The score $\Phi$ evaluates the complete streaming translation against the offline reference.

\subsubsection{Search Framework}

\SIBS{} iteratively refines complete segmentation candidates using beam search.

\textbf{Initialization.}
First, the source text $X$ is split at sentence boundaries into $I$ local search units $(S_1, \ldots, S_I)$. For each $S_i$, $L^{*}$ guides the sampling of segment counts and intra-sentence segmentation points to generate the initial segmentation schemes. The initial segmentation does not use soft linguistic weights; it biases the sampled segmentations toward the target average segment length without enforcing an exact value.

\begin{figure}[htbp]
\centering
\includegraphics[width=0.98\linewidth]{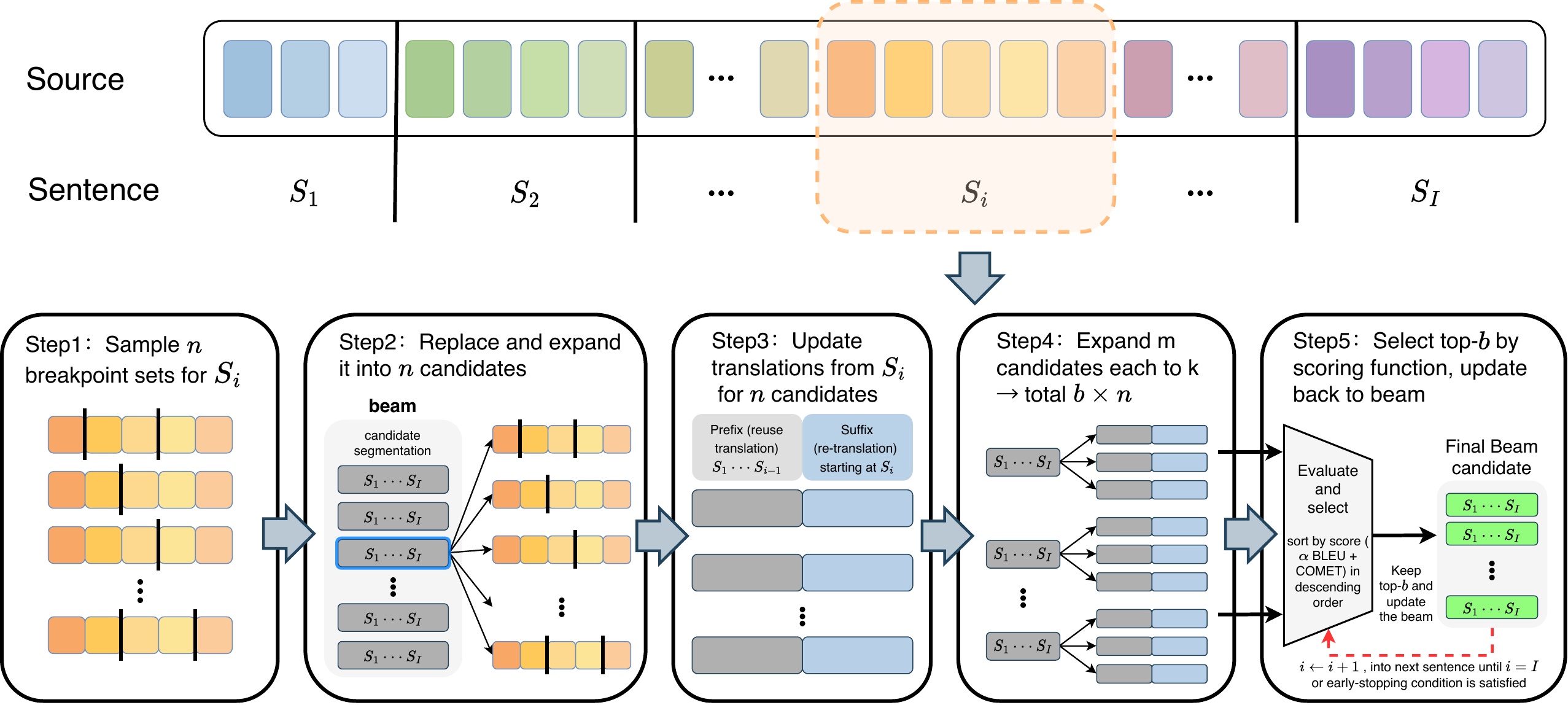}
\caption{Sentence-wise iterative beam search in \SIBS{}. The beam maintains $b$ complete segmentation candidates. For sentence unit $S_i$, we sample $n$ segmentation schemes from a latency-guided distribution reweighted by soft linguistic weights. Each beam candidate produces $n$ siblings by replacing only its segmentation of $S_i$. Each sibling is retranslated from $S_i$ to the end of the text to capture downstream effects. The $b\times n$ new candidates are combined with the current beam, ranked by full-text translation quality, and reduced to the top $b$.}
\label{fig:sibs-beam}
\end{figure}

\textbf{Sentence-wise iteration.} The beam contains $b$ complete segmentation candidates spanning all $I$ sentence units. We set the maximum number of iterations to $N_{\mathrm{iter}}=\gamma I$, where the search multiplier $\gamma$ allows repeated passes over the sentence units. Each iteration refines one sentence unit $S_i$. As shown in Figure~\ref{fig:sibs-beam}, we sample $n$ segmentation schemes from a latency-guided distribution reweighted by soft linguistic weights. For each beam candidate, replacing the segmentation of $S_i$ with these schemes produces $n$ sibling candidates. We retranslate from $S_i$ to the end of the source text to capture the downstream effects of the changed segmentation. We then combine the new candidates with the current beam, rank them by full-text translation quality, and retain the top $b$.

\textbf{Ranking and target-improvement stopping.}
Candidates are ranked by the quality score $\Phi = \alpha\,\mathrm{BLEU} + \mathrm{COMET}$. The two metrics are combined because they capture complementary aspects of translation quality~\cite{glushkova2023bleu,marie2022wmt22}. Latency does not participate directly in ranking; instead, $L^{*}$ indirectly guides latency through the segmentation-point sampling prior. The initial baseline $\Phi_0$ is the highest full-sequence translation quality score among the candidates in the initial beam and remains fixed throughout the search. Target-improvement stopping terminates the search when the current best candidate's score exceeds $\Phi_0$ by more than $\Delta$, or when the maximum number of iterations $\gamma I$ is reached.

\subsubsection{Latency-Guided Boundary Sampling with Soft Linguistic Weights}
Given a sentence unit $S_i$ with $L_i$ words, segmentation-point sampling proceeds in three stages: segmentation-point count sampling, latency candidate generation, and sampling after linguistic reweighting.

\textbf{Boundary-count sampling.}
The ideal segmentation-point count corresponding to $L^{*}$ is defined as $\kappa^{*} = L_i / L^{*} - 1$. To obtain the actual segmentation-point count $\kappa$, we sample a value from $\mathcal{N}(\kappa^{*}, \sigma^2)$ with $\sigma=0.75$, round it to the nearest integer, and then clip it to the valid feasible range.

\textbf{Latency-guided candidate generation.}
For each segmentation-point index $j \in \{1, \dots, \kappa\}$, the ideal position under uniform segmentation is computed as $p_j^{*} = \lfloor L_i \cdot j / (\kappa+1) \rfloor - 1$. Legal positions within the neighborhood $p_j^{*} \pm 2\sigma$ are enumerated, and a latency-based probability $P_{\text{delay}}(p)$ is assigned following $\mathcal{N}(p_j^{*}, \sigma^2)$. This converts the expected-latency prior into a sampleable candidate distribution.

\textbf{Linguistic reweighting.}
The soft linguistic weights $w_{\text{ling}}(p)$ are assigned concurrently: $0.7$ at clause boundaries, $0.5$ at phrase boundaries, and $0.05$ for all other positions. The final segmentation-point sampling probability is obtained by normalizing the product of the latency-based probability and the soft linguistic weight:
\begin{equation*}
  P_{\text{sample}}(p) \propto P_{\text{delay}}(p) \cdot w_{\text{ling}}(p).
\end{equation*}
This multiplicative formulation encourages segmentation points to fall preferentially on natural semantic boundaries while segment lengths are distributed around $L^{*}$. Invalid segmentation candidates, including those with duplicate boundaries, illegal boundary positions, or fewer than $\kappa$ distinct boundaries, are discarded. The sampling procedure repeats until $n$ distinct valid segmentation-point sets are obtained.

\subsubsection{Design Rationale}
\label{sec:sibs-design-motivation}

\textbf{Translator consistency.}
In traditional end-to-end generation schemes, the teacher model and the student model have inconsistent capability distributions, causing a teacher--student capability mismatch. \SIBS{} directly uses the target model itself as the translator, so the segmentation scheme and the translation result are evaluated under the model's own capability, and the searched $\mathcal{P}^*$ is actually achievable by the model, thereby closing the teacher--student gap.

\textbf{Search with full-text feedback.}
Unlike one-shot construction, \SIBS{} determines the segmentation points through search. For every local change to a segmentation point, \SIBS{} re-translates all subsequent segments and scores the resulting complete translation, so that the feedback guiding the search reflects the downstream effect of that change. Meanwhile, \SIBS{} maintains a beam and searches the discrete segmentation space via competition among sibling candidates instead of greedily fixing a single segmentation, so that locally suboptimal candidates with good global potential are preserved and premature convergence to local optima is mitigated.

\textbf{Alignment with downstream RL.}
The search samples boundaries throughout each sentence, using linguistic cues as soft weights rather than hard constraints. This offline exploration discovers high-scoring segmentations with varied commitment patterns. The resulting data diversifies the behaviors learned during SFT and improves the initialization for subsequent RL optimization.

\subsection{Streaming Cold-Start}
\label{sec:sft-training}
Starting from an instruction-tuned model with strong offline translation capability, streaming cold-start teaches the model when to READ additional context and when to WRITE a target segment, while aiming to preserve offline translation quality. The resulting policy $\pi_{\theta_0}$ initializes reinforcement learning in Section~\ref{sec:grpo}.

Given a data instance $d=(X,Y^\star)$ in Eq.~\eqref{eq:data}, \SIBS{} partitions $X$ into $J$ source segments and constructs corresponding target segments that form a high-quality translation $Y'$ with respect to $Y^\star$:
\begin{equation*}
  X = u_1 \oplus \cdots \oplus u_J, \quad
  Y' = v_1 \oplus \cdots \oplus v_J,
\end{equation*}
where $(u_j, v_j)$ is the $j$-th committed segment pair. For segment $j$, let $h_j = \big((u_1, v_1), \ldots, (u_{j-1}, v_{j-1})\big)$ be the committed history, $L_j = |u_j|$ the number of source units in $u_j$, and $u_j^{(r)}$ the prefix consisting of the first $r$ source units of $u_j$. Under unit-level streaming arrivals, the state at the $r$-th unit of $u_j$ follows Eq.~\eqref{eq:state}:
\begin{equation*}
  s_{j,r} = \big(h_j,\, u_j^{(r)}\big),
  \qquad 1 \le r \le L_j.
\end{equation*}
To supervise online READ/WRITE decisions from this segmented trajectory, we construct the base sample set
\begin{equation*}
  \mathcal{D}_{\mathrm{rw}}(d)
  = \bigcup_{j=1}^{J} \{(s_{j,r}, \Read) : 1 \le r < L_j\}
  \cup \{(s_{j,L_j}, \Write(v_j))\}_{j=1}^{J},
\end{equation*}
so that the model waits while $u_j$ is still accumulating and commits $v_j$ once the full span $u_j$ has arrived.

To improve robustness to input granularity, we augment $\mathcal{D}_{\mathrm{rw}}(d)$ with three types of samples: (1) full-sentence commitments; (2) resampled intermediate \Read{} steps with varied input chunk sizes; and (3) finer splits of long segments. These augmentations diversify the \Read{}/\Write{} patterns seen during cold-start and reduce sensitivity to changes in boundaries and input granularity.

Following Section~\ref{sec:interleave}, each sample $(s_n, a_n)$ ($n = 1, \ldots, M$) is serialized into the input $\mathrm{Prompt}(s_n)$ and target response token sequence $o_n = (o_{n,1}, \ldots, o_{n,|o_n|})$, which consists solely of $\EOS{}$ when $a_n = \Read$ and the tokens of $v$ terminated by $\EOS{}$ when $a_n = \Write(v)$. Computing loss only on response tokens, the cold-start objective is
\begin{equation*}
  \mathcal{L}_{\SFT}(\theta)
  = -\frac{1}{\sum_{n=1}^{M} |o_n|} \sum_{n=1}^{M} \sum_{l=1}^{|o_n|}
   \log \pi_\theta\big(o_{n,l} \mid \mathrm{Prompt}(s_n),\, o_{n,<l}\big).
\end{equation*}
Training mixes \SIBS{}-constructed streaming data with generic parallel translation corpora to learn online READ/WRITE behavior while retaining offline translation quality.

\section{\FATGRPOfull{} Training}
\label{sec:grpo}

Starting from the cold-start policy $\pi_{\theta_0}$, we apply \FATGRPOfull{} (\FATGRPO{}) to optimize translation quality and latency. We augment sampled rollouts with local alternative trajectories (Section~\ref{sec:rollout}), compute trajectory-level advantages using \SPA{} (Section~\ref{sec:spa}), and update the policy (Section~\ref{sec:flatten}). Appendix~\ref{app:rl-tricks} describes additional training techniques.

\subsection{Prior-Guided Local Rollout Augmentation}
\label{sec:rollout}

Group-based policy optimization depends on the behavioral diversity of sampled trajectories. In simultaneous translation, independent rollouts may generate different translations but follow similar commitment schedules, especially when the policy concentrates on a narrow set of READ/WRITE behaviors. A finite rollout group may therefore cover only a small region of the quality--latency space.

We augment GRPO root trajectories with two local interventions: \emph{split}, which explores earlier commitment, and \emph{merge}, which explores deferred commitment. Each intervention changes one boundary decision, preserves the preceding history, and regenerates the affected continuation using the rollout policy. These alternatives broaden the candidate commitment schedules available for Pareto-aware comparison.

\subsubsection{Root Sampling}

For each data instance $d$, we obtain $N$ root trajectories by independently running the rollout policy
$\pi_{\theta_{\mathrm{old}}}$:
\begin{equation*}
  \Root_d = \{\tau_i^R\}_{i=1}^{N}.
\end{equation*}

Under a fixed augmentation budget, we prioritize roots with relatively high translation quality and room for latency improvement. This focuses additional sampling on promising regions for alternative commitment schedules. Unselected roots remain in the comparison group.

\subsubsection{Prior-Guided Local Perturbations}

We use translation-informed priors to select plausible boundaries for two types of perturbation.

\paragraph{Split: exploring earlier commitment.}
A split intervention changes an internal READ decision within a relatively long source segment to WRITE. Candidate boundaries are selected using source-length constraints, punctuation cues aligned with input chunks, and source-content balance. A small number of additional valid boundaries are retained at random to preserve exploration diversity.

\paragraph{Merge: exploring deferred commitment.}
A merge intervention targets an existing internal WRITE boundary and changes it into READ, allowing the model to observe additional source context before the next commitment. Candidates are concentrated around short or fragmented segments, subject to merge-length and sentence-boundary constraints, again with a small random quota.

Split and merge thus provide two complementary perturbation directions of the commitment schedule. Split explores lower-latency behavior through earlier commitment, whereas merge explores whether additional source context can recover translation quality.

\subsubsection{Shared-Prefix Branching}

Each child branches from a selected root at one boundary chosen from the heuristic and randomly retained candidates above. We preserve the pre-boundary trajectory, flip the READ/WRITE decision, and regenerate the continuation using $\pi_{\theta_{\mathrm{old}}}$. At a merge boundary, forced READ emits only $\EOS{}$. At a split boundary, forced WRITE suppresses $\EOS{}$ at the first decoding step (\texttt{min\_tokens}${}=1$), leaving $\mathrm{Prompt}(s_t)$ unchanged, and samples a non-empty target segment autoregressively until $\EOS{}$. The shared prefix provides a common context for comparing alternative commitment decisions, while the regenerated continuation allows subsequent decisions and translations to adapt.

This branching pattern is related to intermediate-state continuation sampling in VinePPO~\cite{kazemnejad2025vineppo} and common-parent sampling in TreeRPO~\cite{yang2025treerpo}. Here, it augments the trajectory candidate pool rather than constructing step-level advantage estimators.

\subsubsection{Augmented Candidate Group}

Let $\Child_d$ denote the set of child trajectories retained after validity and quality filtering. Combining them with the root trajectories forms the augmented comparison group $\Group_d = \Root_d \cup \Child_d$. The resulting group pairs naturally sampled behaviors with prior-guided local alternatives around them, broadening the diversity of commitment schedules available for comparison under a limited rollout budget.

\subsection{Satisficing Pareto Advantage}
\label{sec:spa}
Fixed-weight linear scalarization cannot cover non-convex regions of the Pareto frontier~\cite{bhatnagar2026pareto,hayes2022practical,liu2024omd}. We therefore follow ParetoPO in computing trajectory-level advantages through Pareto dominance~\cite{li2026paretopo}. However, Pareto ranking can favor poor but extremely fast translations, while excessive latency reduction can cause an unrecoverable collapse in translation quality. Satisficing Pareto Advantage (\SPA{}) addresses these risks through quality-satisficing ranking (Section~\ref{sec:median-pareto}) and latency satisficing within ranks (Section~\ref{sec:latency-satisficing})~\cite{arumugam2024satisficing,skalse2022lexicographic}. For each augmented group $\Group_d$, we compute:

\begin{align}
\hat{\ell}_i &= \max(\ell_i, \ell^{*}), \quad
\tilde{q}_i = \frac{q_i - \mu_q}{\sigma_q}, \quad
\tilde{\ell}_i = \frac{\mu_{\hat{\ell}} - \hat{\ell}_i}{\sigma_{\hat{\ell}}}
\quad\;\text{(clipping and z-score normalization)} \nonumber \\
c_i &= w_q \cdot \tilde{q}_i + w_\ell \cdot \mathbb{I}\!\left[\tfrac{1}{|\Group_d|}\!\sum_{k=1}^{|\Group_d|} \ell_k > \ell^{*}\right] \cdot \tilde{\ell}_i
\quad\;\text{(composite score with group-mean gating)} \nonumber \\
\rho_i &= \text{QualitySatisficingParetoRanking}\!\left(\{(q_k,\ell_k)\}_{k=1}^{|\Group_d|}, i\right)
\quad\;\text{(quality-satisficing Pareto ranking)} \nonumber \\
A_i^{\text{raw}} &= (\rho_{\max} - \rho_i + 1) + \eta \cdot \left(\frac{c_i - c_{\rho_i}^{\min}}{c_{\rho_i}^{\max} - c_{\rho_i}^{\min}} - 0.5\right)
\quad\;\text{(rank base score with intra-rank perturbation)} \nonumber \\
A_i &= \frac{A_i^{\text{raw}} - \mu_{A^{\text{raw}}}}{\sigma_{A^{\text{raw}}}}
\quad\;\text{(group-wise z-score normalization)} \label{eq:final}
\end{align}

where $q_i$ and $\ell_i$ denote trajectory quality and latency, $\ell^{*}$ is the latency threshold, $\mu$ and $\sigma$ are group-wise means and standard deviations, and $\mathbb{I}$ is the indicator function. Here, $\rho_i$ is the quality-satisficing Pareto rank, $\rho_{\max}=\max_i\rho_i$, and $c_{\rho}^{\min}$ and $c_{\rho}^{\max}$ are the minimum and maximum composite scores within rank $\rho$; the min-max fraction is defined as $0.5$ when these coincide. We set $w_q=w_\ell=\eta=0.5$. Adjacent rank bases differ by one, while the intra-rank min-max normalization bounds the perturbation to $[-\eta/2,\eta/2]$. Since $\eta<1$, scores cannot overlap across ranks, and group-wise z-score normalization preserves their ordering. Algorithm~\ref{alg:spa} in Appendix~\ref{app:spa} provides detailed pseudocode for the computation.

\subsubsection{Quality-Satisficing Pareto Ranking}
\label{sec:median-pareto}

In simultaneous translation, directly using standard Pareto ranking to stratify rewards may allow the model to obtain spurious Pareto advantages through shortcut behaviors. For example, it may generate an extremely short translation of only 1--2 tokens, whose quality is poor but whose latency $\ell_i$ is extremely low. Under the standard Pareto dominance relation, trajectory $i$ dominates trajectory $j$ if and only if $i$ is no worse than $j$ in both the quality and latency dimensions and strictly better in at least one:
\begin{equation*}
i \succ j \;\Longleftrightarrow\; q_i \geq q_j \;\land\; \ell_i \leq \ell_j \;\land\; (q_i > q_j \lor \ell_i < \ell_j)
\end{equation*}
The problem is that low-quality trajectories, by virtue of their extremely low latency, are hard for other trajectories to dominate, and often occupy Pareto Rank 1, thereby systematically favoring the ``poor but fast'' policy and diverting training from the optimization objective of translation quality.

To this end, quality-satisficing Pareto ranking introduces a median quality-floor rule on top of the standard dominance relation. We use the within-group median rather than a fixed threshold because translation quality varies substantially across prompts, requiring a quality floor adaptive to each group. We take the within-group quality median $m = \operatorname{median}(\{q_i\})$ as the dividing line, and mandate that all trajectories with quality no lower than the median unconditionally dominate all trajectories with quality lower than the median:
\begin{equation*}
\forall i: q_i \geq m,\; \forall j: q_j < m \;\Longrightarrow\; i \succ j
\end{equation*}
Under this relation, non-dominated sorting successively extracts the nondominated trajectories among those remaining, assigns them the next rank starting at $\rho_i=1$, and removes the extracted frontier. This repeats until the group is exhausted; $\rho_{\max}=\max_i\rho_i$ is the number of extracted frontiers. Dominance-count bookkeeping is provided only in Algorithm~\ref{alg:spa}.

\subsubsection{Latency Satisficing}
\label{sec:latency-satisficing}

Latency satisficing limits the intra-rank preference for faster trajectories once latency is sufficiently low. Unlike an unclipped weighted score that continues to reward latency reduction, \SPA{} clips the latency entering the composite score at $\ell^{*}$. Trajectories with $\ell_i \leq \ell^{*}$ thus share the same latency contribution, so further reductions do not increase this contribution and comparisons among these trajectories within a rank depend only on quality.

Group-mean gating extends this threshold-based control to the whole trajectory group. When $\bar{\ell} = \frac{1}{|\Group_d|}\sum_{k=1}^{|\Group_d|} \ell_k > \ell^{*}$, both quality and clipped latency remain in the composite score; when $\bar{\ell} \leq \ell^{*}$, the latency term is switched off and intra-rank ordering depends only on quality. Clipping operates on individual trajectories, whereas gating operates on the group. Both regulate intra-rank preferences without replacing the median quality floor or changing the dominance relation used for Pareto ranking, preserving the quality--latency multi-objective formulation.

\subsection{Trajectory Flattening and Policy Update}
\label{sec:flatten}

We flatten valid trajectories into action-level samples and broadcast each trajectory's advantage $A_i$ from Eq.~\eqref{eq:final} to its trainable response tokens, denoting the value at token $(s,l)$ by $A_{s,l}$. All root READ/WRITE responses are trainable; for children, shared-prefix replay and non-target forced steps are masked out, retaining only the edit boundary and responses regenerated after the edit. Let $r_{s,l} = \pi_\theta(o_{s,l} \mid p_s, o_{s,<l}) / \pi_{\theta_{\mathrm{old}}}(o_{s,l} \mid p_s, o_{s,<l})$; the actor update is then:
\begin{equation}
\begin{split}
  \mathcal{L}_{\mathrm{actor}}
  = {} & -\mathbb{E}_{s,l \in \mathcal{M}_s}
  \Big[\min\!\Big(r_{s,l} A_{s,l},\ \clip(r_{s,l}, 1-\eps, 1+\eps)\, A_{s,l}\Big) \\
  & - \beta_{\KL} \KL_{s,l}\Big]
  - \lambda_{\text{read}}\,\mathcal{H}_{\text{read}}
  - \lambda_{\text{write}}\,\mathcal{H}_{\text{write}}.
\end{split}
  \label{eq:actor-loss}
\end{equation}
where $\KL_{s,l} = \log \frac{\pi_\theta(o_{s,l} \mid p_s, o_{s,<l})}{\pi_{\mathrm{ref}}(o_{s,l} \mid p_s, o_{s,<l})}$ is the observed-token log-ratio relative to the reference policy $\pi_{\mathrm{ref}}$ and $\beta_{\KL}$ is its coefficient, and $\mathcal{H}_{\text{read}}$ and $\mathcal{H}_{\text{write}}$ are the average policy entropies over the trainable tokens of READ steps and of WRITE steps, respectively, and $\eps$ is the clipping range. Setting $\lambda_{\text{read}}=\lambda_{\text{write}}$ recovers a single entropy coefficient, and the asymmetric choice used here is described in Appendix~\ref{sec:aeb}.

\section{Experiments}
\label{sec:experiments}

\subsection{Experimental Setup}
\label{sec:exp-setup}

\paragraph{Training Details.} 
\label{sec:training-details}
Our base model is Qwen2.5-14B-Instruct, which has been further optimized for conventional translation and already possesses strong translation capability. On top of this base model we perform a two-stage optimization: streaming cold-start followed by Pareto-aware reinforcement learning. In the first stage, we cold-start the model into streaming translation using segment-aligned data constructed by \SIBS{}. For each language direction we construct segment-aligned data from 10K raw parallel samples. The \SIBS{} search uses an average segment length $L^{*}=7.0$ words/characters, a beam size of $5$, and $5$ segmentation-point schemes sampled per iteration. The multiplier $\gamma$ is set per data source such that $\gamma I\ge 30$. The cold-start training uses LoRA fine-tuning with rank $8$, scaling factor $32$, a learning rate of $1\times10^{-5}$, and an effective batch size of about 262K tokens. In the second stage, we perform GRPO training on the cold-started model. Translation quality is a weighted combination of BLEU and COMET with weights $0.2{:}0.8$. Latency is the mean segment length with a threshold of 7.0. The quality and latency weights are $0.5{:}0.5$, the intra-rank perturbation coefficient is $\eta=0.5$, the rollout size is 32, the sampling temperature is 0.7, and the learning rate is $2\times10^{-7}$.

\paragraph{Baselines.} Since few text-to-text simultaneous translation models release open weights, we compare not only against open-source text-to-text models but also against speech-to-text models and systems. Specifically, we compare against two recent open-source models, EAST-8B~\cite{fu2025east} and InfiniSST~\cite{ouyang2025infiniSST}, and two mainstream commercial simultaneous interpretation systems, Commercial-A and Commercial-B. To ensure comparability across different input modalities, we uniformly use the lossless content of the modality each model or system supports as its input.

\paragraph{Benchmarks.}
We evaluate our model on several open-source English--Chinese and Chinese--English simultaneous translation benchmarks. ACL 60/60 comprises five evaluation talks and 416 gold-aligned sentences in En--Zh. RealSI contains ten continuous documents per direction. For newstest2021, we evaluate the 1,002 En--Zh and 1,948 Zh--En official segments, using reference A for the main results. For CoVoST~2, the En--Zh evaluation uses the fixed random-5,000 subset, whereas Zh--En uses all 4,898 test clips. Except for newstest2021, which provides only text-modality input, all other benchmarks provide both audio and text modalities. In addition, the training analysis in Section~\ref{sec:exp-training-analysis} uses two in-house business-domain sets, Internal Set~1 and Internal Set~2, to monitor training. RealSI is also used there, but only to evaluate intermediate checkpoints and track training trends.

\paragraph{Evaluation metrics.}
We report BLEU and COMET for translation quality. To measure latency on a common source-word axis across modalities, we align the ASR transcripts of speech-based systems with the gold source text. For newstest2021 and CoVoST~2, we compute standard sentence-level LAAL. For ACL 60/60 and RealSI, a document-wide length ratio would conflate local variation in translation length ratios with emission delay. Following Pol\'ak et al.~\cite{polak2025better}, we use SoftSegmenter to resegment each continuous hypothesis at gold reference sentence boundaries while preserving each emitted word's original source-axis position, and average the segment-level LAAL over all reference segments. For translation quality, COMET is computed on both long-form benchmarks (ACL 60/60 and RealSI) after resegmenting continuous hypotheses to gold reference sentences via mWER. BLEU is computed at the corpus level. Throughout, word-LAAL denotes LAAL computed on the source-word axis, per sentence on short-form benchmarks and averaged over reference segments on long-form benchmarks, and word-CW denotes CW on the same axis. The training-analysis figure reports segment lengths in tokens as token-CW. LAAL and CW are defined as follows:
\begin{equation}
  \mathrm{LAAL}
  = \frac{1}{N_{\mathrm{cut}}}
    \sum_{i=1}^{N_{\mathrm{cut}}}
    \left(\bar{g}_i - \frac{i-1}{\gamma_{\mathrm{LAAL}}}\right),
  \qquad
  \gamma_{\mathrm{LAAL}}
  = \frac{\max(|Y^{\tau}|,|Y^\star|)}{|X|},
  \label{eq:exp-laal}
\end{equation}
\begin{equation}
  \mathrm{CW}=\frac{1}{J}\sum_{j=1}^{J}\Delta x_j,
  \qquad
  \Delta x_j = g(j)-g(j-1) = |u_j|,
  \label{eq:exp-cw}
\end{equation}
where, in Eq.~\eqref{eq:exp-laal}, $\bar{g}_i$ is the number of source words read when the $i$-th output word is emitted, output words are indexed from $1$, and $N_{\mathrm{cut}}=\min\{i:\bar{g}_i=|X|\}$ includes the first word emitted once the entire source is available (or equals $|Y^{\tau}|$ if no such word exists), and $\gamma_{\mathrm{LAAL}}$ is the length ratio of the longer of the output $Y^{\tau}$ and the reference $Y^\star$ to the source $X$. In Eq.~\eqref{eq:exp-cw}, $g(j)$, $u_j$ and $J$ are the WRITE positions, source segments and number of WRITE actions defined in Section~\ref{sec:state}, so that $\Delta x_j$ is the number of source units read between the $(j{-}1)$-th and the $j$-th WRITE, and CW is the mean source segment length.

\subsection{Main Results}
\label{sec:exp-main-results}

\begin{figure*}[t]
  \centering
  \includegraphics[width=0.98\textwidth]{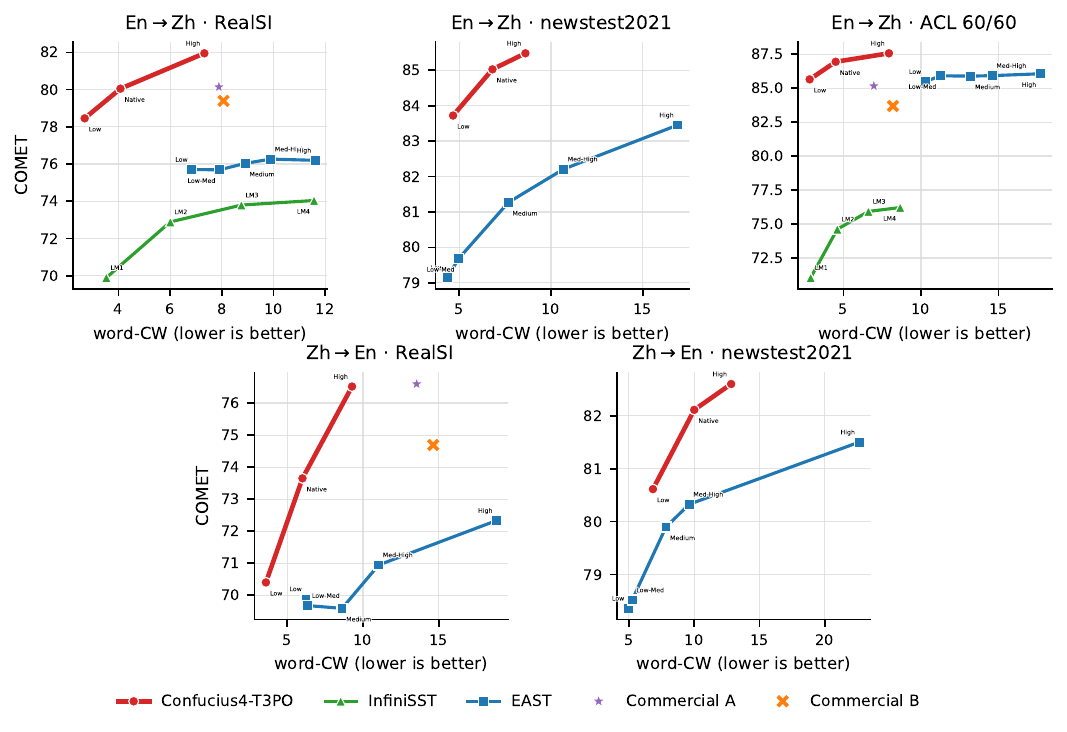}
  \caption{COMET--word-CW comparison across external benchmarks.  Columns are RealSI, newstest2021, and ACL 60/60; rows are En--Zh and Zh--En.  Lines connect the configured low-to-high operating points of the same released model or fixed FAT-GRPO checkpoint, without pruning non-monotonic points. Point labels denote Low/Native/High for FAT-GRPO, the five official latency settings for EAST-8B, and LM1--LM4 for InfiniSST; Commercial-A and Commercial-B each provide one point.  Audio-system word-CW values are canonical source-axis projections.  The ACL Zh--En cell is left empty because the canonical ACL benchmark is En--Zh only.}
  \label{fig:external-main-pareto}
\end{figure*}

Figure~\ref{fig:external-main-pareto} compares our model against two open-source models and two mainstream commercial simultaneous interpretation systems on the RealSI, newstest2021, and ACL 60/60 benchmarks. Some models or systems cannot be evaluated on a given benchmark because they do not support text-modality input or the corresponding language direction. We evaluate our model at three latency settings---low, native, and high. For the other models, when their latency is controllable, we follow their official instructions to adjust the corresponding latency level and report their performance at each level. As shown in the figure, our model exhibits a strong quality--latency trade-off. At the high-latency setting, its translation quality substantially surpasses all compared open-source models across every benchmark, outperforms both commercial systems on ACL 60/60 and RealSI En--Zh, and matches Commercial-A on RealSI Zh--En while achieving 31.5\% lower word-CW. At the low-latency setting, it retains a relatively high quality level while attaining a clear latency advantage over the commercial systems, and it achieves higher translation quality than the compared open-source models at comparable latency. Table~\ref{tab:acl-main-comparison} further reports the concrete quality--latency metrics of our model alongside the other open-source models and commercial systems on the ACL 60/60 benchmark, and Table~\ref{tab:fat-grpo-main} reports the quality--latency metrics of our model across all four benchmarks. Overall, our open-source model delivers strong quality--latency performance across multiple benchmarks, clearly outperforms the other open-source models, and attains a level competitive with mainstream commercial simultaneous interpretation systems.

\begin{table*}[t]
  \centering
  \small
  \setlength{\tabcolsep}{6pt}
  \begin{tabular}{@{}lllrr@{}}
    \toprule
    System & Input Modality & Latency Level & COMET$\uparrow$ & word-CW$\downarrow$ \\
    \midrule
    FAT-GRPO & Text & Low & 85.65 & \textbf{2.82} \\
    FAT-GRPO & Text & Native & 86.95 & 4.50 \\
    FAT-GRPO & Text & High & \textbf{87.57} & 7.93 \\
    \midrule
    EAST-8B & Text & Low & 85.48 & 10.29 \\
    EAST-8B & Text & Low-medium & 85.91 & 11.26 \\
    EAST-8B & Text & Medium & 85.89 & 13.22 \\
    EAST-8B & Text & Medium-high & 85.93 & 14.60 \\
    EAST-8B & Text & High & 86.06 & 17.69 \\
    \midrule
    InfiniSST & Audio & LM1 & 71.05 & 2.89 \\
    InfiniSST & Audio & LM2 & 74.62 & 4.60 \\
    InfiniSST & Audio & LM3 & 75.93 & 6.61 \\
    InfiniSST & Audio & LM4 & 76.22 & 8.66 \\
    Commercial-A & Audio & Default & 85.16 & 6.96 \\
    Commercial-B & Audio & Default & 83.69 & 8.20 \\
    \bottomrule
  \end{tabular}
  \caption{Quality and latency metrics of \FATGRPO{} and the compared open-source models and mainstream commercial systems on the ACL 60/60 benchmark across different latency settings.}
  \label{tab:acl-main-comparison}
\end{table*}

\begin{table*}[t]
  \centering
  \small
  \setlength{\tabcolsep}{7pt}
  \begin{tabular}{@{}llrrrr@{}}
    \toprule
    Dataset & Direction & BLEU$\uparrow$ & COMET$\uparrow$
      & word-LAAL$\downarrow$ & word-CW$\downarrow$ \\
    \midrule
    ACL 60/60 & En--Zh & 45.18 & 86.95 & 4.38 & 4.50 \\
    RealSI & En--Zh & 30.15 & 80.05 & 3.99 & 4.07 \\
    RealSI & Zh--En & 19.70 & 73.65 & 4.72 & 6.01 \\
    newstest2021 & En--Zh & 30.73 & 85.03 & 5.58 & 6.81 \\
    newstest2021 & Zh--En & 24.24 & 82.11 & 8.15 & 10.01 \\
    CoVoST~2 random-5k & En--Zh & 43.58 & 88.77 & 5.89 & 6.23 \\
    CoVoST~2 test & Zh--En & 24.81 & 81.90 & 12.04 & 12.94 \\
    \bottomrule
  \end{tabular}
  \caption{Quality and latency metrics of \FATGRPO{} across multiple open-source simultaneous translation benchmarks under the native latency setting.}
  \label{tab:fat-grpo-main}
\end{table*}

\subsection{Inference-Time Operating Points}
\label{sec:exp-threshold}

We additionally test whether a single set of weights can expose nearby quality--latency operating points by shifting the READ/WRITE decision margin. At non-terminal steps ($t<T$), we control latency by applying a first-token logit bias of $-\tau_{\mathrm{wait}}$ to READ stop tokens during greedy decoding, with positive thresholds encouraging earlier commitments and negative thresholds encouraging additional waiting. The native model uses $\tau_{\mathrm{wait}}=0$.  We use one shared setting $\tau_{\mathrm{wait}}=+0.9375$ to encourage more frequent commits and one shared setting $\tau_{\mathrm{wait}}=-0.85$ to encourage additional waiting. These thresholds are fixed across all datasets and both directions; they are not tuned independently for individual test sets.

Table~\ref{tab:fat-grpo-threshold} reports changes relative to the native policy.  The $+0.9375$ setting reduces word-CW and word-LAAL in all seven evaluation slots, but decreases COMET in all seven and loses 2.30--5.69 BLEU. The $-0.85$ setting consistently increases both word-CW and word-LAAL across all seven slots while improving both BLEU (+0.84--4.69) and COMET (+0.18--2.87) in all seven slots.

\begin{table*}[t]
  \centering
  \scriptsize
  \setlength{\tabcolsep}{3.5pt}
  \begin{tabular}{@{}llrrrrrrrr@{}}
    \toprule
    & & \multicolumn{4}{c}{$\tau_{\mathrm{wait}}=+0.9375$}
      & \multicolumn{4}{c}{$\tau_{\mathrm{wait}}=-0.85$} \\
    \cmidrule(lr){3-6}\cmidrule(l){7-10}
    Dataset & Dir. & $\Delta$BLEU & $\Delta$COMET & $\Delta$word-LAAL & $\Delta$word-CW
      & $\Delta$BLEU & $\Delta$COMET & $\Delta$word-LAAL & $\Delta$word-CW \\
    \midrule
    ACL 60/60 & En--Zh & -5.69 & -1.30 & -1.64 & -1.68 & +3.13 & +0.62 & +3.53 & +3.43 \\
    RealSI & En--Zh & -4.09 & -1.59 & -0.64 & -1.38 & +2.15 & +1.90 & +2.96 & +3.25 \\
    RealSI & Zh--En & -4.58 & -3.25 & -2.15 & -2.41 & +4.69 & +2.87 & +2.77 & +3.27 \\
    newstest2021 & En--Zh & -2.70 & -1.30 & -1.28 & -2.15
      & +1.65 & +0.45 & +1.14 & +1.80 \\
    newstest2021 & Zh--En & -4.43 & -1.50 & -1.88 & -3.16
      & +2.14 & +0.49 & +2.14 & +2.83 \\
    CoVoST~2 random-5k & En--Zh & -2.30 & -0.62 & -1.36 & -1.46
      & +0.84 & +0.18 & +0.93 & +0.93 \\
    CoVoST~2 test & Zh--En & -2.90 & -1.13 & -3.31 & -3.23
      & +0.98 & +0.31 & +2.02 & +1.78 \\
    \bottomrule
  \end{tabular}
  \caption{Inference-time threshold control for the same FAT-GRPO weights. All entries are differences from the native policy ($\tau_{\mathrm{wait}}=0$). Negative $\Delta$word-CW indicates shorter mean source segments.}
  \label{tab:fat-grpo-threshold}
\end{table*}

Crucially, threshold control is an external intervention on the decision boundary learned during training.  A nonzero threshold can move decoding away from high-probability trajectories under the native policy.  It can alter not only emission timing, but also segmentation, visible context, and all subsequent translations.  We therefore do \emph{not} claim lossless latency control.  Every operating point is re-decoded and re-scored on the complete test sets, and its quality change is reported explicitly.

\subsection{Evolution of Quality--Latency Pareto Frontiers}
\label{sec:exp-training-analysis}
\begin{figure*}[t]
  \centering
  \includegraphics[width=0.98\textwidth]{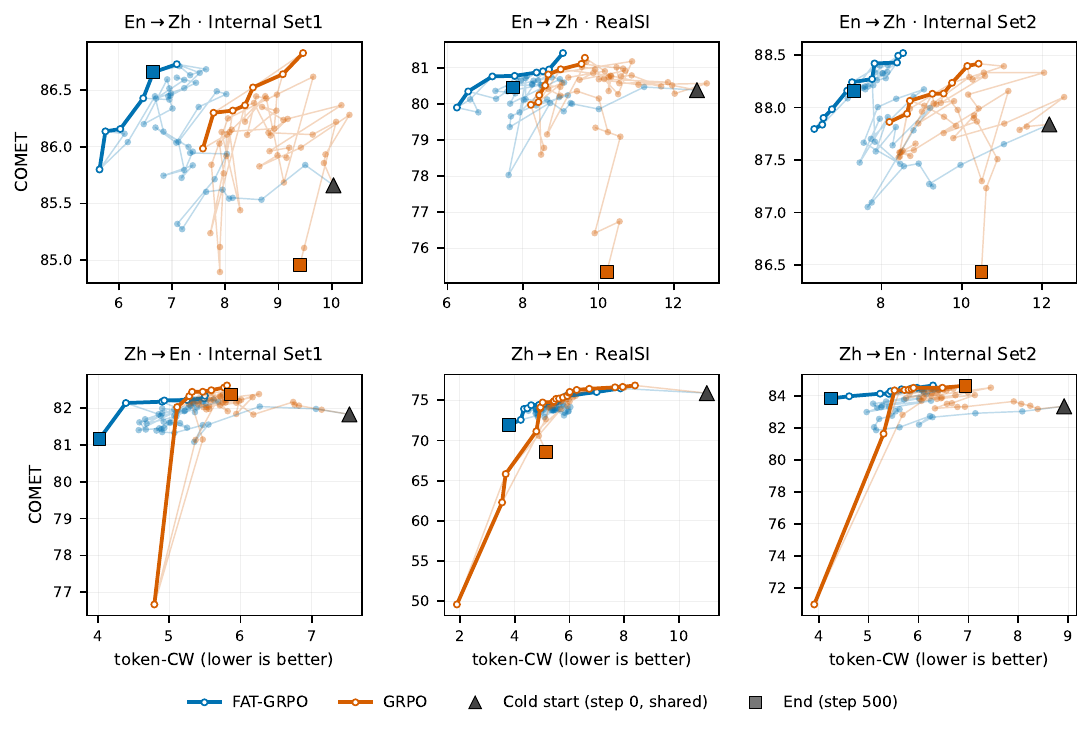}
  \caption{Training-time COMET--segment-length exploration on two in-house business-domain monitoring sets (Internal Set~1 and Internal Set~2) and RealSI. RealSI is used here only to evaluate intermediate checkpoints and track training trends.  The \FATGRPO{} arm uses child-augmented trajectories with the \SPA{} advantage, while the GRPO reference optimizes a weighted scalar reward of quality and latency. Faint paths follow training-step order and solid paths show the within-arm Pareto subsets ordered from lower to higher mean segment length.  Triangles and squares mark steps 0 and 500, respectively. The CW axis is measured in tokens. Both arms use the same mixed bilingual training data.}
  \label{fig:training-frontier-dynamics}
\end{figure*}

To observe how the quality--latency frontier evolves over training iterations, we plot the frontier evolution in Figure~\ref{fig:training-frontier-dynamics}. At the same iteration, we contrast the frontier advancement of our \FATGRPO{} algorithm with that of the standard GRPO algorithm. Here the GRPO baseline employs a standard quality--latency weighted reward augmented with a simple latency-clipping mechanism, which closely resembles the SeqPO algorithm~\cite{xu2025seqpo}. We keep this clipping in the baseline because, without it, the GRPO-trained model tends to keep reducing latency along the initial quality--latency trade-off line instead of expanding the Pareto frontier, which can lead to a quality collapse. The figure shows that, rather than merely sliding along the initial quality--latency trade-off line, our \FATGRPO{} algorithm keeps pushing the quality--latency Pareto frontier outward over training. Compared with the standard GRPO algorithm, it pushes the quality--latency Pareto frontier substantially further while effectively preventing the policy from sliding into the extremely low-latency regime, yielding a more favorable quality--latency trajectory over training.

\section{Conclusion}
\label{sec:conclusion}
We organize simultaneous machine translation optimization into a two-stage pipeline: streaming cold-start on segment-aligned data constructed by \SIBS{}, followed by Pareto-aware reinforcement learning. The two stages target different bottlenecks and serve complementary roles. On the data side, \SIBS{} constructs segment-aligned data consistent with the true online state, without human interpretation data or annotated alignment, and its soft linguistic weights bias sampling rather than imposing a hard constraint on the segmentation space; such data cold-starts a general-purpose translation model into streaming interleaved translation. On the optimization side, \FATGRPO{} addresses the multi-objective conflict through the Satisficing Pareto Advantage (\SPA{}), complemented by auxiliary training techniques that support training stability and gradient quality. Experiments show that the full framework advances the quality--latency Pareto frontier.

\bibliographystyle{plain}
\bibliography{references}

\clearpage
\appendix
\section{Satisficing Pareto Advantage Pseudocode}
\label{app:spa}

\begin{algorithm}[htbp]
\caption{\SPAfull{} (\SPA{})}
\label{alg:spa}
\footnotesize
\begin{algorithmic}[1]
\Require trajectory group $\mathcal{G} = \{(\tau_i, q_i, \ell_i)\}_{i=1}^{N}$, threshold $\ell^{*}$, weights $w_q, w_\ell$, perturbation coefficient $\eta$
\Ensure group-wise normalized advantages $\{A_i\}_{i=1}^{N}$
\State \textbf{// Step 1: latency clipping}
\For{$i = 1$ to $N$}
    \State $\hat{\ell}_i \gets \max(\ell_i, \ell^{*})$
\EndFor
\State \textbf{// Step 2: z-score normalization}
\State $\tilde{q}_i \gets (q_i - \mu_q)/\sigma_q$, $\tilde{\ell}_i \gets (\mu_{\hat{\ell}} - \hat{\ell}_i)/\sigma_{\hat{\ell}}$
\State \textbf{// Step 3: group-mean gating}
\State $\bar{\ell} \gets \frac{1}{N}\sum_i \ell_i$
\State $w_\ell^{\text{eff}} \gets w_\ell \cdot \mathbb{I}[\bar{\ell} > \ell^{*}]$
\State $c_i \gets w_q \cdot \tilde{q}_i + w_\ell^{\text{eff}} \cdot \tilde{\ell}_i$
\State \textbf{// Step 4: median quality floor + Pareto ranking}
\State $m \gets \operatorname{median}(\mathbf{q})$
\State $\texttt{dominates}[i] \gets \emptyset$, $\texttt{dom\_count}[i] \gets 0$ for all $i$
\For{$i = 1$ to $N$}
    \For{$j = 1$ to $N$}
        \If{$(q_i \geq q_j \land \ell_i \leq \ell_j \land (q_i > q_j \lor \ell_i < \ell_j))$ \textbf{or} $(q_i \geq m \land q_j < m)$}
            \State $\texttt{dominates}[i].\texttt{append}(j)$, $\texttt{dom\_count}[j] \gets \texttt{dom\_count}[j] + 1$
        \EndIf
    \EndFor
\EndFor
\State $\rho_i \gets 0$ for all $i$, $\rho \gets 1$
\While{$\exists i: \rho_i = 0$}
    \State $\mathcal{F} \gets \{i \mid \texttt{dom\_count}[i] = 0 \land \rho_i = 0\}$
    \ForAll{$i \in \mathcal{F}$}
        \State $\rho_i \gets \rho$
        \ForAll{$j \in \texttt{dominates}[i]$}
            \State $\texttt{dom\_count}[j] \gets \texttt{dom\_count}[j] - 1$
        \EndFor
    \EndFor
    \State $\rho \gets \rho + 1$
\EndWhile
\State $\rho_{\max} \gets \max_i \rho_i$
\State \textbf{// Step 5: rank-layered advantage}
\For{$\rho = 1$ to $\rho_{\max}$}
    \State $B_\rho \gets \rho_{\max} - \rho + 1$
    \State $\hat{c}_i \gets (c_i - \min_{j \in \mathcal{G}_\rho} c_j)/(\max_{j \in \mathcal{G}_\rho} c_j - \min_{j \in \mathcal{G}_\rho} c_j) \quad \forall i \in \mathcal{G}_\rho$, or $0.5$ if $\max_{j \in \mathcal{G}_\rho} c_j = \min_{j \in \mathcal{G}_\rho} c_j$
    \State $A_i^{\text{raw}} \gets B_{\rho_i} + \eta \cdot (\hat{c}_i - 0.5)$
\EndFor
\State \textbf{// Step 6: group-wise z-score normalization}
\State $A_i \gets (A_i^{\text{raw}} - \mu_{A^{\text{raw}}})/\sigma_{A^{\text{raw}}}$
\State \Return $\{A_i\}_{i=1}^{N}$
\end{algorithmic}
\end{algorithm}

\clearpage
\section{Other RL Training Techniques}
\label{app:rl-tricks}

\subsection{Asymmetric Entropy Bonus}
\label{sec:aeb}

Policy entropy naturally decreases during GRPO training. In simultaneous
translation the READ decision is easier to learn than WRITE and therefore
reaches a low entropy state earlier, which collapses exploration before the
two decisions settle jointly. Rather than applying one global entropy
coefficient to both, we weight the entropy of each decision separately through
$\lambda_{\text{read}}$ and $\lambda_{\text{write}}$ in Eq.~\eqref{eq:actor-loss},
with $\lambda_{\text{read}} > \lambda_{\text{write}} \ge 0$. The larger weight
on READ keeps that decision non-deterministic for longer and extends the window
in which alternative READ and WRITE combinations are still sampled, while
WRITE stays close to the standard setting. Once a better READ and WRITE policy
is found the two decisions become deterministic on their own, so the final
entropy still settles at a low level, but at a better policy.

\subsection{Trajectory-Grouped Mini-Batch}
\label{sec:tgb}

The rollout unit is the trajectory, and each trajectory contains $H$ action steps, expanding into $H$ training samples. If the mini-batch were organized in units of samples, the number of gradient updates per training step would become $N_{\tau} \cdot \bar{H} / M$ ($N_{\tau}$ trajectories, $\bar{H}$ average steps, $M$ mini-batch capacity), far exceeding the intended number controlled by the trajectory count. Excessive updates repeatedly trigger the clip mechanism, causing policy drift to accumulate despite the KL penalty, accompanied by entropy explosion, gradient-norm spikes, and severe fluctuations in the PPO KL-divergence statistic, ultimately leading to training collapse. We therefore group the mini-batch by trajectory, aligning the update unit with the rollout unit: all samples of the same trajectory are placed in the same mini-batch, and the number of mini-batches is computed in units of trajectories ($N_{\mathrm{mb}} = \lfloor N_{\tau} / M_{\text{traj}} \rfloor$). Since step counts vary greatly across trajectories, we balance the token load across mini-batches so that the total token counts remain comparable. Correspondingly, the loss normalization denominator is corrected from $M_{\text{traj}}$ to the actual number of effective tokens in the mini-batch, avoiding gradient-scaling distortion.

\subsection{Token-Mean Loss Aggregation}
\label{sec:token-mean}

Each trajectory is expanded into two types of training samples: a READ step produces only one EOS token, while a WRITE step contains a translation segment, and their effective token counts can differ by tens of times. Under seq-mean-token-mean aggregation, the single READ token and the tens of WRITE tokens would obtain equal voting weight in the final loss, so READ steps would dominate the gradient simply because such samples are over-represented in count, a share that does not match the decision complexity of READ, and the translation-quality gradient would be substantially diluted. We therefore adopt token-mean aggregation, which averages the loss over all effective tokens within the mini-batch, so that each token is weighted equally and each sample's contribution is proportional to its token count. This lets READ and WRITE tokens participate in gradient computation with equal weight according to their actual counts, avoiding disproportionate amplification of a single decision signal under sample-level aggregation.

\end{document}